\documentclass[letterpaper, 10 pt, conference]{ieeeconf}  %

\IEEEoverridecommandlockouts                              %

\usepackage{graphics} %
\usepackage{epsfig} %
\usepackage{mathptmx} %
\usepackage{times} %
\usepackage{amsmath} %
\usepackage{amssymb}  %
\usepackage{hyperref}
\usepackage{booktabs}
\usepackage{balance}
\usepackage{xcolor}
\usepackage{capt-of}
\usepackage[subtle,tracking=normal,wordspacing=normal]{savetrees}

\title{\LARGE \bf 
Safety-Conditioned Motion Tracking for Humanoid Robots
}

\author{Daniel Morton\(^{1,2}\) \quad Marco Pavone\(^{2,4}\) \quad Carmelo Sferrazza\(^{1}\) \quad Koushil Sreenath\(^{1.3}\)
\\
\(^1\)Amazon FAR \quad \(^2\)Stanford University \quad \(^3\)UC Berkeley \quad \(^4\)NVIDIA Research 
\thanks{Work done during the internship of Daniel Morton at Amazon Frontier AI \& Robotics (FAR). Correspondence: \texttt{dmorton@stanford.edu}}
} %

\begin{document}

\IEEEaftertitletext{%
  \vspace{-6mm}
  \begin{center}
    \includegraphics[width=\textwidth]{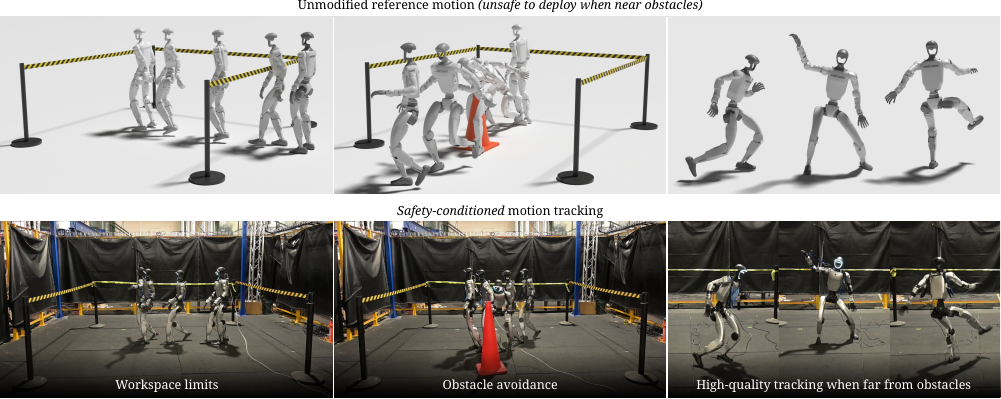}
    \captionof{figure}{\textbf{How can we constrain highly-dynamic, hard-to-model motion tracking for humanoids?} We study the inherent conflicts between agile motion tracking and safety, and propose an observation structure and training curriculum to enable expert policies to maintain \textit{both} tracking performance and safety. Shown above: hardware experiments on the Unitree G1, tracking an unmodified reference motion from the LAFAN1 set which, when tracked blindly, would result in collisions with obstacles and departure from a predefined workspace. With our \textit{safety-conditioned} policy, the robot remains collision-free while maintaining high-quality tracking performance when unconstrained.}
    \label{fig:teaser}
  \end{center}
}

\maketitle
\thispagestyle{empty}
\pagestyle{empty}

\begin{abstract}

Reinforcement learning has recently enabled humanoid robots to track agile reference motions, but blindly tracking these motions (with no knowledge of the external environment) can quickly lead to damage or injury to the robot, its surroundings, and any people in close proximity. Purely model-based safety layers provide an initial approach to addressing these problems, but these typically require strong assumptions about the dynamics model and contacts to work reliably. To reduce assumptions and address this gap in humanoid safety, we present a procedure for training whole-body tracking policies in a \textit{safety-conditioned} manner, allowing the robot to capably track a reference motion when far from obstacles, and minimally adjust its behavior to remain safe when obstacles are near. In experiments on highly-constrained scenes, we demonstrate a reduction in expected constraint violation magnitude of 97\% across a suite of reference motions, and show successful transfer to collision-free motion tracking on hardware. Our findings extend to cases where we evaluate on collision geometry \textit{unseen in training}, and with \textit{runtime-adjusted} conservatism parameters. Broadly, results suggest that safety can be learned as a natural extension of motion tracking. Code and additional media are available at: {\small\url{https://amazon-far.github.io/safe_motion_tracking}}
\end{abstract}

\section{Introduction}

Whole-body motion tracking policies for humanoid robots have seen rapid progress in recent years, driven by advancements in GPU-parallelized simulation \cite{mittal2025isaac, makoviychuk2021isaac, mujoco_playground_2025, brax2021github, mujocowarp2025, zakka2026mjlablightweightframeworkgpuaccelerated}, RL \cite{schulman2017proximal,rudin2022learning}, and hardware. %

These policies (such as \cite{liao2026beyondmimic, he2025asap}) follow a similar recipe, broadly originating from \cite{2018-TOG-deepMimic}: given an input reference motion or animation of the robot or character, train an expert policy via RL to track this motion in a dynamically-feasible manner, given a simulated model of the low-level control, actuator dynamics, and contacts. Works such as \cite{ze2025twist2, luo2026sonic} extend this to the general motion tracking setting, training a single policy on a large dataset to track arbitrary inputs.

However, these input motions are frequently designed for an empty, flat-ground environment, with no notion of external obstacles. As such, the trained policy similarly has no awareness of collision geometry, and deploying this in realistic settings that are \textit{not} an infinite flat plane can easily become unsafe. This is unfortunately something that has become relatively common of late, as humanoid capabilities have increased at a rate faster than safety, resulting in injury to people in close proximity. Thus, there is an immediate need for methods which can incorporate safety and environmental awareness into the whole-body tracking setting.

\textit{Remark}: The term \textit{safety} can imply many things, including collision avoidance, fall avoidance, joint-limit and self-collision avoidance, and higher-level notions of safety during manipulation and human-robot interaction. In this paper, we focus our efforts on robot-to-external-obstacle collision avoidance.

In the context of humanoid whole-body tracking, an \textit{ideal} safety method should be (1) minimally-invasive, in the sense that safety should not cause a degradation in tracking performance unless strictly necessary, (2) give a firm safety guarantee, such that collisions can never occur during nominal operation, and (3) be efficient to compute during both training and inference. Prior work in model-based safety filters for humanoids \cite{morton2026constrained} seeks to achieve these three desiderata, and \textit{in the settings where the model holds}, this works well. However, this condition is often very difficult to maintain in normal operations of a humanoid robot, where contact modes are constantly changing, where state estimates can be incorrect, and where actuators are not driven by direct torque control. Additionally, the more dynamic the motion, the more likely the model is to be wrong precisely when it matters most: filtering the actions of a policy midway through a one-legged spin or a cartwheel (where contact modes are hard to model analytically) can just as easily cause a fall as prevent a collision. A model-based filter must be conservative to account for this, and conservatism is directly at odds with agile tracking.

This motivates the need for a method that can rely on fewer modeling assumptions, and that can operate across all regimes that a humanoid robot realistically operates in: from quasi-static double-support standing, to highly agile motions with hard-to-model contacts and statically-unstable modes. As these assumptions are eliminated, so too are any purely-model-based safety methods that require such assumptions, and likewise for any firm safety guarantees. Thus, we again turn to RL, and empirical, probabilistic notions of safety. The central question of this paper, then, is \textit{how do we design safety methods that are compatible with agile whole-body tracking?} That is, can collision avoidance be incorporated directly into a dynamic motion tracking policy, such that the same policy can dance, kick, and flip when unimpeded, and carefully maneuver around obstacles when it must?

If we use RL both for training the motion tracking policy \textit{and} for enforcing safety constraints, what is the best way to structure and train such a \textit{safety-conditioned} tracking policy? We propose that safety can be learned as an additional adaptation stage on top of a nominal (unsafe) policy, with the addition of new safety terms to the observation space, an adversarial obstacle sampling strategy, and a curriculum to increase the strictness of constraint enforcement throughout training. Though collision avoidance and motion tracking have directly conflicting goals (avoiding an obstacle inherently requires introducing tracking error to an unsafe reference motion), we find that through careful design of the observation terms and the training procedure, such a safety-conditioned policy can successfully track the nominal reference when unimpeded, and safely avoid obstacles when necessary, in the desired minimally-invasive manner.

\subsection{Related Work}

Safety for RL-based humanoid control has taken on both model-based and learning-based forms. Recently, ConstrainedMimic \cite{morton2026constrained} wraps a pre-trained general motion tracking policy in a whole-body control barrier function (CBF) safety filter at inference time, enforcing constraints without requiring retraining of the base policy. This works well if there are good estimates of the contact mode, dynamics, and robot state throughout operation, but this setting is quite limited in practice. CBF-RL \cite{yang2025cbf} and PAC-MAN \cite{yang2026pacman} move the CBF filter into the training loop, for both locomotion and dynamic obstacle avoidance (dodgeball). Click and Traverse \cite{xue2026collisionfreehumanoidtraversalcluttered} trains a navigation and locomotion policy for collision avoidance in cluttered indoor scenes, using potential-field-inspired terms during training. These works all provide insights towards how collision avoidance terms may be used during the training process, but none consider the agile motion tracking case. Outside of humanoids, Constraints as Terminations \cite{chane2024cat} reformulates constraint satisfaction for quadruped locomotion as a stochastic termination of the episode; a strategy which we employ during the final stage of our curriculum.

On the tracking side, we build on the recipe of BeyondMimic \cite{liao2026beyondmimic} for single-reference expert policies, and draw on TWIST2 \cite{ze2025twist2} and SONIC \cite{luo2026sonic} for the general motion tracking case. None of these works (nor DeepMimic \cite{2018-TOG-deepMimic} or ASAP \cite{he2025asap} before them) consider obstacles in the environment -- the policy is blind to anything beyond its own proprioception and the reference.

\subsection{Statement of Contributions and Paper Organization}

With this, our contributions can be summarized as \textit{an observation design and training strategy for adding safety-awareness to whole-body tracking policies}. Concretely, we seek to answer the following questions: (1) Can a pre-trained motion tracking policy be adapted to learn safety, rather than trained from scratch with safety active? (2) What new observations does such a policy need, and how should they be structured to be invariant to the number and type of obstacles in the scene? (3) What should the reward, termination, and obstacle sampling look like for the policy to reach highly-reliable rates of collision avoidance, without forgetting its prior motion tracking performance? 
In Section \ref{sec:method}, we provide an overview of this strategy and its core components, and in Section \ref{sec:results} we analyze the performance against nominal (non-safety-conditioned) motion tracking policies, in adversarial environments and scenes with geometry unseen during training. In this section, we further describe runtime-variation of the safety conditioning, enabling tunable safety behavior without retraining the policy, and other design considerations.

\section{Safety-Conditioned Motion Tracking}
\label{sec:method}

\subsection{Preliminaries: RL for Whole-Body Motion Tracking}

To train a safety-conditioned motion tracking policy, we first need a recipe for training a nominal, unsafe tracking policy. For expert policies trained on a single reference, we follow BeyondMimic \cite{liao2026beyondmimic} -- this subsection follows directly from this work. 

We consider a policy where the input is a kinematic reference, defined on the generalized coordinates of the robot, \(q\), which may not necessarily be dynamically feasible. At a 50~Hz control rate, the policy receives proprioceptive state information \(o_{\text{prop}}\) (including joint position, velocity, and IMU state), and the desired reference motion terms, \(o_{\text{ref}}\). 

We train these motion tracking policies with no global state estimation terms \((x, y, \theta)\) provided to the actor network, such that the nominal policy can be deployed without external localization. As such, this implies that the tracking will naturally experience drift in the unobservable components, compared to the nominal reference. 

As in \cite{liao2026beyondmimic}, the policy is trained with PPO \cite{schulman2017proximal} and an asymmetric actor-critic structure, with both the actor and critic being relatively small \((512\times256\times128)\) MLPs. We also similarly find that adaptive reference state initialization, where the initial state of the episode is sampled based on the ``difficulty" of a given section of the motion, is useful for the policy to be able to learn a challenging segment, particularly in early stages of training. Domain randomization (random pushes, friction coefficients, and inertial variation), training hyperparameters, reward terms, and the MDP specification more broadly matches that of \cite{liao2026beyondmimic}.

Later sections of this paper also study the case of \textit{general motion tracking}, where a single policy is trained on a large dataset of motions to be capable of tracking arbitrary kinematic inputs. For this, we depart from \cite{liao2026beyondmimic} slightly, retaining many of the core ideas but including insights from \cite{luo2026sonic, ze2025twist2}. Namely, we keep the standard MLP structure of the policy from \cite{liao2026beyondmimic} (but scale up the size), and train on the dataset from \cite{ze2025twist2}. Tracking failure bins for adaptive reference state initialization no longer make sense when motions are sampled across a large dataset; this aspect is removed for the general motion tracking case. Beyond this, the observation, reward, and termination structure is (roughly) identical between the single-reference and general tracking policies, and likewise for the safety procedure described below.

\subsection{An Observation Model for Safe Whole-Body Control}
\label{sec:observation}

For a whole-body tracking policy to be aware of collision avoidance constraints, it first requires a compact yet well-defined set of observation terms that fully represent the current safety of the robot. Ideally, such observation terms should be (1) invariant to the number or ordering of obstacles in the environment (including when there are no obstacles), (2) generalizable to different obstacle geometries and sensor modalities (i.e. segmented RGBD or pointcloud data), and (3) efficiently computed at training and inference time. 
Our proposed structure draws similarities to prior work in control barrier functions (CBFs) \cite{morton2026constrained, yang2025cbf} and potential functions \cite{xue2026collisionfreehumanoidtraversalcluttered} for RL and humanoid control, though we specifically depart from firm adherence to the structures in these papers.

\subsubsection{Robot Collision Model}

We represent the robot with a reduced-order spherical decomposition of the G1 geometry at 10 key points: the hands, feet, knees, elbows, pelvis, and torso. These spheres are used to compute the distance metrics that form the safety observation terms, while a full-order decomposition of 46 spheres (from \cite{morton2026frax}) is used for the penalty terms during training, and for all evaluations. We find that this compact subset is adequate for the tasks considered here, and keeps the size of the safety observation small.

\subsubsection{Proximity Metric}
\label{sec:proximity_metric}

For each sphere \(i\) on the robot collision model, let \(d_{ij}\) denote the signed distance between sphere \(i\) and obstacle \(j\), and let \(\mathcal{O}_i\) denote the \(m\) nearest obstacles to sphere \(i\). We first compute a smoothed distance to the scene via a softmin,
\begin{equation}
    d_i = -\frac{1}{\kappa}
    \log\sum_{j\in\mathcal{O}_i}\exp(-\kappa d_{ij})
    \label{eq:softmin_distance}
\end{equation}
where \(\kappa\) is a smoothing parameter. This strikes a balance between being overly myopic to a single nearest obstacle (a hard \(\min\)) and being overly concerned with every possible collision in the scene, many of which are not immediately relevant -- while keeping the resulting metric smooth as the nearest obstacle changes. By construction, \(d_i\) is invariant to the number and ordering of obstacles in the scene, and \(d_i \to \infty\) when no obstacles are present.

From this distance, we then define a \textit{proximity} metric,
\begin{equation}
    p(d) =
    \begin{cases}
        \exp(-\alpha d) & d\geq 0 \\
        1-\alpha d & d<0
    \end{cases}
    \label{eq:proximity}
\end{equation}
with decay factor \(\alpha\). This is somewhat related to a signed distance field, but with a few properties that we find to be important. First, the proximity is exactly 0 when there are no obstacles in the environment (or when they are far enough away to be fully non-binding), and the exponential ramp keeps this continuous, rather than performing an explicit clipping at some predefined interaction distance. This is what allows the proximity terms to be zero by construction in an empty scene, which we make use of in Section \ref{sec:curriculum}. Second, the proximity is exactly 1 at the boundary of safety, giving a well-defined boundary between the safe and unsafe sets (similar to a signed distance field, but shifted such that this boundary sits at 1 rather than 0). Third, the proximity is linear inside the unsafe set, and thus remains well-defined when a collision \textit{does} occur. Potential fields often include terms which ``blow up" at the boundary, whereas CBFs are well-defined across both the safe and unsafe sets -- we want the final trained policy to behave sensibly when momentarily pushed into an unsafe state (see the recovery-aware termination in Section \ref{sec:curriculum}), and thus we also want the observation terms to be well-defined there. In this case, \(p - 1\) is directly proportional to the distance required to exit the unsafe set.

The main tuning parameters here are \(m\) (the number of closest obstacles to consider for each sphere on the robot collision model), \(\kappa\) (the softmin smoothing parameter), and \(\alpha\) (the exponential decay factor). We use \(m = 3\), \(\kappa=10~\mathrm{m}^{-1}\) and \(\alpha=2~\mathrm{m}^{-1}\) as our nominal values, though as we show in Section \ref{sec:results}, \(\alpha\) may also be adjusted at runtime to tune the conservatism of the policy.

\subsubsection{Safety Observation}
For each sphere on the reduced-order robot collision model, we append an observation of 
\begin{equation}
    o_i =
    \left[
    p_i,\ \dot p_i,\ \nabla_{x_i}p_i,\
    p_{i, t+0.5},\ p_{i, t+1.0}
    \right],
    \label{eq:safety_observation}
\end{equation}
where for some \(i^{th}\) sphere in the model, \(p_i\) is the proximity metric for that sphere from \eqref{eq:proximity}, \(\dot p_i\) is the rate of change of proximity, \(\nabla_{x_i}p_i \in \mathbb{R}^3\) is the gradient of proximity with respect to the sphere position, and (if future motion information is available) \(p_{i, t+\Delta t}\) indicates the proximity of that sphere if the robot were to track the reference for some time \(\Delta t\) into the future. Future motion information is available for expert policies trained to track a single predefined reference motion, whereas this info is not known in advance for tasks like teleoperation (in this case, these terms match \(p_i\)). In general, each term seeks to make the policy aware of (1) how close the robot's collision bodies are to obstacles and how fast they are moving towards them, (2) in what direction is more or less safe, and (3) if the robot continues to track the reference from its current state, does this lead to an unsafe future state.

All values are represented in the robot's local (pelvis) frame, to be amenable to estimates from onboard perception only. To compute \(\dot p_i\) and \(\nabla_{x_i}p_i\), we use automatic differentiation through \eqref{eq:softmin_distance} and \eqref{eq:proximity}, with velocities computed via finite differencing \(x_i\) across timesteps. On a realistic perception system, these estimates of obstacle distances will be noisy, and as such, we train the actor and critic in an asymmetric form where the critic receives the privileged noise-free observations, and the actor receives noise values realistic to what would be seen at deployment.

\subsection{A Training Procedure for Safe Whole-Body Control}
\label{sec:training}

With these observation terms defined, we now consider how to incorporate this into the training procedure. In general, we already know that the standard recipe of \cite{liao2026beyondmimic} can reliably train a tracking policy for any motion in the LAFAN1 dataset \cite{harvey2020robust} -- so rather than training both tracking and safety jointly from scratch, we consider a strategy where safety is applied through a secondary set of observations and an additional stage in a curriculum, after first learning reliable tracking performance.

Thus, this procedure takes on two main steps: (1) train the nominal expert tracking policy with no observability of safety constraints; (2) add observability of safety constraints to the policy, and train with safety incorporated into the reward and termination structure of the MDP. 

Within this second step, we require a means of making the robot aware of every possible conflict that may arise during operation, and a procedure to reflect the obstacle avoidance task in the MDP while simultaneously not forgetting the underlying tracking goals. These two requirements motivate our adversarial sampling strategy, and our training curriculum, described in the following subsections. 

\subsubsection{Adversarial Sampling}

Throughout the safety curriculum, we apply an \textit{adversarial, reference-conditioned sampling} strategy to incorporate obstacles into the training environment. This strategy seeks to continually sample obstacles such that there is \textit{meaningful interaction} between the humanoid robot and the obstacles during the training process. In short, we ask ``if the robot continued to track the reference motion from its current state, where will it be in a few seconds, and how can we sample an obstacle to directly interfere with this motion". Ideally, at every segment of the motion, the robot has experienced a conflict between its tracking objective and collision avoidance across the full span of its body, and learned to resolve this conflict. 

For this strategy, we stick exclusively to spherical representations of obstacles, and likewise for the robot geometry. Distance metrics and gradients for sphere-sphere pairs are simple to compute, only requiring forward kinematics to the respective point on the robot, and no tracking of obstacle or link rotations. This is by definition an approximation to the true collision metrics, but empirically, we find that this representation works well (in that the robot can learn collision avoidance from an approximate observation), and strikes a balance between being overly approximate (modeling the robot as a single lumped rigid body) and overly precise (modeling the exact mesh geometry of every link). 

\begin{table}%
\centering
\smallskip %
\caption{Hyperparameters for Obstacle Sampling}
\setlength{\tabcolsep}{10pt}
\label{tab:sampling_hparams}
\begin{tabular}{@{}lc@{}}
\toprule
Parameter           & Value or Range \\ \midrule
Max active spheres in the scene      & 3           \\
Look-ahead time (w.r.t. the reference motion)          & 2.0 - 4.0 s \\
Obstacle lifetime            & 4.0 - 6.0 s \\
Position standard deviation & 0.25 m       \\
Radius      & 0.1 - 0.4 m \\
Distractor ratio    & 0.2         \\
Empty scene ratio   & 0.1         \\ 
Rejection sampling proposals   & 8         \\ 
Rejection sampling min. clearance   & 0.05 m     \\\bottomrule
\end{tabular}
\end{table}

We sample the following values, further described in Table \ref{tab:sampling_hparams}: (1) the obstacle position and radius, sampled about the nominal reference motion at an additionally sampled look-ahead time, (2) a lifetime of the obstacle, such that after the interaction between the robot and obstacle occurs it naturally despawns from the environment, (3) a fraction of ``distractor" obstacles which are included in the observation but will not impede the motion of the robot, and (4) a fraction defining what episodes experience a fully empty scene (so that the robot does not ``forget" how to track the unimpeded reference motion). We also employ a rejection sampling strategy to ensure that sampled obstacles do not immediately intersect with the current robot state -- this is useful for slower motion segments, where an obstacle sampled \(\sim2-3\) seconds ahead in the motion may still conflict with the current robot pose.

\subsubsection{Training Curriculum}
\label{sec:curriculum}

On top of the non-safety-aware training of a nominal motion tracking policy, we consider a two-stage safety curriculum, to provide a gradual introduction to safety while maintaining the underlying tracking performance. To begin, we take our pre-trained checkpoint, and append a zero-initialized block to the first-layer weights, to account for the expanded observation size of the safety terms. This preserves the original policy output exactly at the start of the safety curriculum, regardless of the values of the new observation terms, and since the proximity terms of \eqref{eq:safety_observation} are themselves zero in an empty scene, the policy only ever \textit{needs} to depart from its nominal behavior when an obstacle is in proximity. This can be viewed as a simple form of model surgery or transfer learning: the network architecture, and all weights beyond this first-layer block, are carried over directly from the nominal policy.

Then, we train a \textit{penalty} stage: with probability \(p_{obs}=0.5\), a sampled scene has (virtual) obstacles for the robot to avoid via the sampling strategy above, and the remainder of the scenes remain the same empty environment as seen while training the nominal tracking policy. In this stage, we include the following term in the reward: 
\begin{equation}
    r^{pen}_t =
    - \lambda_s
    \sum_{i,j}\max(0,-d_{ij,t})
    \label{eq:safety_reward}
\end{equation}
i.e., a linear penalty on constraint violation between all robot-obstacle pairs, computed against the higher-fidelity 46-sphere collision model for a more ``ground-truth" understanding of safety than the reduced-order model used in the observations. As in Sec. \ref{sec:proximity_metric}, \(d_{ij}\) is the signed distance metric between robot/obstacle spheres \(i, j\), where \(d \leq 0\) implies that the bodies are in collision, and \(\lambda_s = 10\) is a penalty coefficient. 

Following this penalty stage, we then train a \textit{termination} stage, where, inspired by \cite{chane2024cat}, the episode is terminated at each timestep with probability \(p_{term}\) proportional to the magnitude of constraint violation
\begin{equation}
    \begin{aligned}
        p_{\mathrm{term}}
        &= \operatorname{clip}\!\left(
        \beta\sum_{i,j}\max(0,-d_{ij}),\,0,\,1
        \right) 
    \end{aligned}
    \label{eq:termination}
\end{equation}
where \(\beta = 10~\mathrm{m}^{-1}\) is a termination coefficient, defining the proportionality between constraint violation and the termination probability. The penalty term of \eqref{eq:safety_reward} remains active in this stage. Intuitively, a penalty alone allows the policy to ``buy" a small violation in exchange for tracking reward (and, as we see in Section \ref{sec:results}, it does exactly this), whereas termination cuts off all future reward -- a much stronger signal that a violation is never worth it. Empirically, we also observed that this two stage penalty/termination structure led to small yet noticeable (\(\sim5-10\%\)) improvements over just skipping to termination directly.

In addition, we incorporate a \textit{recovery-aware} aspect to this termination strategy. During nominal operation, a slight stumble or unexpected disturbance may push the robot momentarily into the unsafe set, and these violating states should be represented during training to allow the robot to smoothly exit conflict. For a small fraction (10\%) of the environments, we initialize the robot explicitly in conflict, with the same penalty terms as in \eqref{eq:safety_reward}, but with a flag to disable termination. After the robot departs the conflict region, we re-enable this termination flag such that any subsequent violations lead to a termination.  

We train all policies on 4xL40S GPUs, with 4096 envs per GPU, 30k iterations for the nominal motion tracking task, and 20k iterations for each of the penalty and termination stages. Note that for many of the LAFAN1 motions, 30k iterations is more than enough to be able to track the reference reliably; only the very hardest motion segments (\texttt{dance1}'s cartwheels) necessitate the longer schedule.

\section{Experiments and Results}
\label{sec:results}

Our experiments seek to answer the three questions posed in the introduction. First, can a nominal tracking policy be adapted to enforce safety, and does this hold across both a range of motions and a range of obstacle geometries (including those unseen during training)? Second, what does this cost in terms of tracking performance, both near obstacles and in an empty scene? Third, how does this learned approach compare to a model-based safety filter in the regime where such a filter is valid, and can the resulting safety behavior be tuned at runtime without retraining? Throughout, we evaluate expert policies trained on a subset of eight motions from the LAFAN1 dataset \cite{harvey2020robust}, on the Unitree G1.

\subsection{Evaluating Safety Across Motions and Environments}

\begin{figure}[t]
    \centering
    \smallskip
    \includegraphics[width=\linewidth]{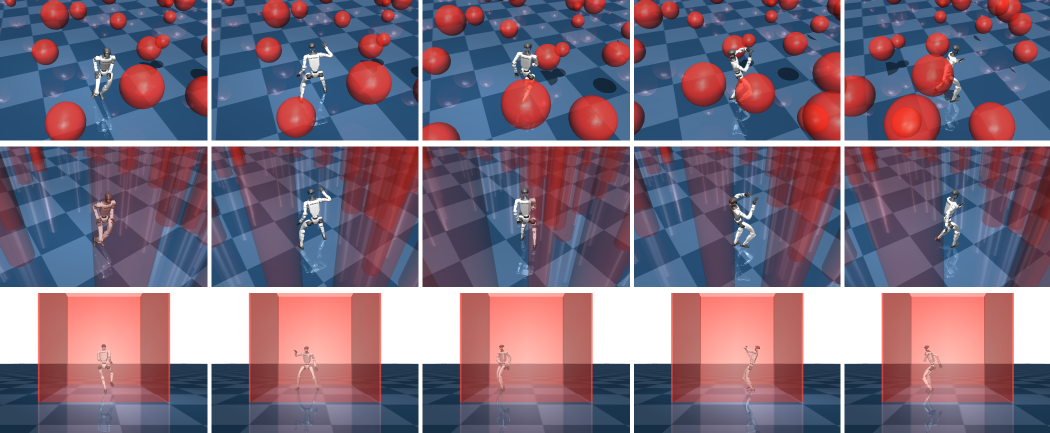}
    \caption{\textbf{Simulation environments for evaluating performance (tracking and safety).} Top: ``spheres" (similar to the obstacle geometry seen during training), middle: ``cylinders", bottom: ``box".}
    \label{fig:eval_envs}
    \vspace{-3mm}
\end{figure}

\begin{table*}[htbp]
  \centering
  \smallskip
  \caption{Constraint Violation Comparison Across Evaluation Environments (in integrated distance, \(m \cdot s\))}
  \setlength{\tabcolsep}{7pt} %
  \label{tab:constraint_violations}
  \begin{tabular}{l *{12}{c}}
    \toprule
    & \multicolumn{4}{c}{Spheres} 
    & \multicolumn{4}{c}{Cylinders (OoD)} 
    & \multicolumn{4}{c}{Box (OoD)} \\
    \cmidrule(lr){2-5} \cmidrule(lr){6-9} \cmidrule(lr){10-13}
    Motion 
    & \begin{tabular}[c]{@{}c@{}}Viol.\\(nom)\end{tabular}
    & \begin{tabular}[c]{@{}c@{}}Viol.\\(pen)\end{tabular}
    & \begin{tabular}[c]{@{}c@{}}Viol.\\(term)\end{tabular}
    & \begin{tabular}[c]{@{}c@{}}Pct.\\Red.\end{tabular}
    & \begin{tabular}[c]{@{}c@{}}Viol.\\(nom)\end{tabular}
    & \begin{tabular}[c]{@{}c@{}}Viol.\\(pen)\end{tabular}
    & \begin{tabular}[c]{@{}c@{}}Viol.\\(term)\end{tabular}
    & \begin{tabular}[c]{@{}c@{}}Pct.\\Red.\end{tabular}
    & \begin{tabular}[c]{@{}c@{}}Viol.\\(nom)\end{tabular}
    & \begin{tabular}[c]{@{}c@{}}Viol.\\(pen)\end{tabular}
    & \begin{tabular}[c]{@{}c@{}}Viol.\\(term)\end{tabular}
    & \begin{tabular}[c]{@{}c@{}}Pct.\\Red.\end{tabular} \\
    \midrule
    dance1          & 0.62 & 0.04 & 0.00 & 99.68  & 0.69 & 0.02 & 0.00 & 100.00 &  2.95 &  0.01 & 0.00 & 100.00 \\
    fallAndGetUp1   & 0.75 & 0.19 & 0.02 & 97.79  & 0.87 & 0.11 & 0.02 &  98.20 &  7.29 &  0.09 & 0.00 & 100.00 \\
    fight1          & 1.79 & 0.35 & 0.04 & 97.71  & 2.18 & 0.23 & 0.03 &  98.73 & 15.50 &  0.21 & 0.07 &  99.57 \\
    fightAndSports1 & 1.02 & 0.21 & 0.01 & 99.05  & 1.48 & 0.21 & 0.01 &  99.22 & 11.33 &  0.27 & 0.02 &  99.83 \\
    jumps1          & 1.71 & 0.11 & 0.00 & 99.78  & 1.89 & 0.06 & 0.03 &  98.54 & 12.13 &  0.00 & 0.00 & 100.00 \\
    run2            & 3.97 & 1.27 & 0.05 & 98.77  & 4.10 & 0.96 & 0.10 &  97.68 & 52.29 &  0.90 & 0.19 &  99.64 \\
    sprint1         & 2.63 & 1.45 & 0.37 & 86.02  & 3.03 & 1.33 & 0.35 &  88.58 & 49.50 & 10.77 & 1.89 &  96.18 \\
    walk1           & 1.49 & 0.05 & 0.00 & 100.00 & 1.35 & 0.03 & 0.00 & 100.00 &  9.00 &  0.03 & 0.00 &  99.99 \\
    \midrule
    Mean            & 1.75 & 0.46 & 0.06 & 97.35  & 1.95 & 0.37 & 0.07 &  97.62 & 20.00 &  1.54 & 0.27 &  99.40 \\
    \bottomrule
    \addlinespace
    \multicolumn{13}{l}{\footnotesize Note: ``nom", ``pen", and ``term" refer to the nominal, penalty, and termination curriculum stages, respectively.} \\
    \multicolumn{13}{l}{\footnotesize ``viol" refers to our integrated distance violation metric -- essentially, an area under the histogram of Fig. \ref{fig:dance1_results}.}
    \vspace{-3mm}
  \end{tabular}
\end{table*}
To study the performance of our method, we construct three different scenes for evaluation, all using MuJoCo's CPU backend (i.e., for some limited sim-to-sim evals, as the policies were trained in MuJoCo-Warp on GPU). The ``spheres" environment matches the distribution of obstacles seen during training, but in a static scene, rather than sampled on-the-fly. Our other environments, ``cylinders" and ``box", are out-of-distribution (OoD) scenes with geometric primitives (cylinders and planes) which are \textit{unseen} during training. The ``cylinders" environment effectively treats every obstacle as an infinitely tall cylinder for planar avoidance, whereas ``box" enforces a keep-in region around the robot, so that it is forced to track the motion within a restricted workspace. Visuals of our \texttt{dance1} policy in each of the three environments are shown in Figure \ref{fig:eval_envs}. For each environment, we also evaluate the performance of the nominal policy, and policies trained after each of the penalty and termination stages of our curriculum.

From Table \ref{tab:constraint_violations}, we observe the following trends. On slow, less dynamic motions (\texttt{walk1}), the safety-conditioned policy achieves near-perfect constraint enforcement. For the broad majority of the LAFAN1 subset we consider, we also see 97\% to 100\% reduction in violation -- impressive, considering that this subset contains some highly dynamic dance, fight, and jumping motions. Notably, this holds on the cylinders and box environments as well, despite the policy only ever having seen spherical obstacles during training. This suggests that the proximity representation of Section \ref{sec:observation} allows the policy to respond to the \textit{metric} (how close, how fast, and in what direction), rather than to the geometry that produced it. The only motion that is consistently difficult to enforce safety on is \texttt{sprint1}, partly due to the inherent speed of the reference motion, but also due to the highly leaned-forward posture of the robot during the sprinting motion. While such a leaned posture is dynamically stable when accelerating, it is not stable when standing still, and this causes a hard-to-resolve conflict between safety and tracking.

Consistently, we also see that the penalty curriculum stage reduces violations, but it is the additional termination stage that truly brings the safety enforcement to near-perfect rates. This matches the intuition of Section \ref{sec:curriculum}: with only a penalty, the policy is still willing to trade a small violation for tracking reward.

\subsection{Tradeoffs in Safety and Tracking}

\begin{figure*}[ht]
    \centering
    \smallskip
    \includegraphics[width=0.9\linewidth]{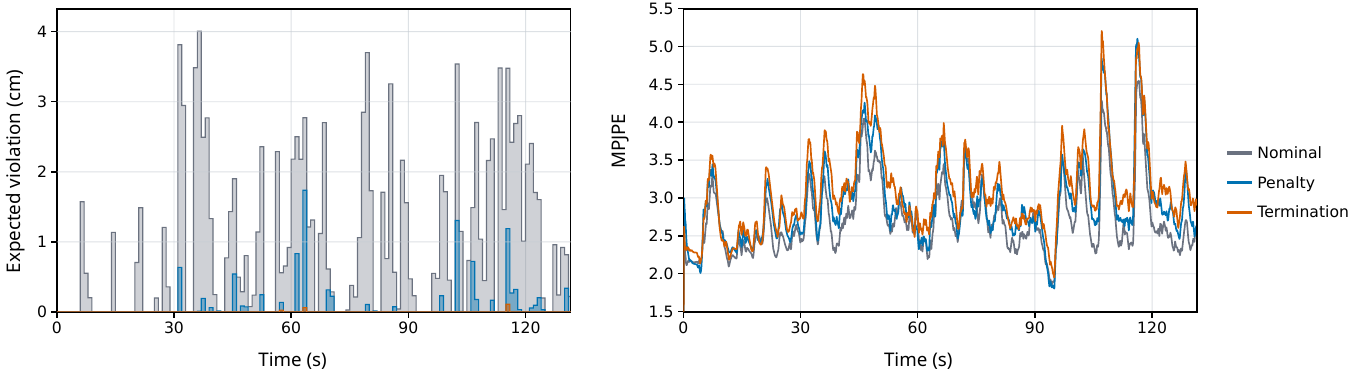}
    \caption{\textbf{Balancing the competing objectives of safety and tracking}: On LAFAN1's \texttt{dance1\_subject1}, we look at the trends in constraint violation over the duration of the trajectory (left) across the multiple stages of our safety-aware curriculum, and the impact on tracking performance (right). We find that constraint violation decreases with each stage of the curriculum with the final trained policy exhibiting very low expected violation, at minimal cost to tracking error (measured via MPJPE on an \textit{unconstrained} environment).}
    \label{fig:dance1_results}
    \vspace{-3mm}
\end{figure*}

While the statistics of Table \ref{tab:constraint_violations} are promising, we also find it informative to observe the trends in constraint violation behavior across the full trajectory, rather than just looking at a single metric. Within the LAFAN1 dataset, a single motion frequently has a wide range of difficulty, when it comes to both tracking performance and safety enforcement. Consider, for instance, the \texttt{dance1} motion: this one motion contains simple walking motions, statically-unstable stumbles, foot-skidding shuffles, and (most challengingly) two cartwheels. Naturally, we anticipate that both motion tracking performance and safety will suffer in the more dynamic sections of this motion.

To study this, we break up this motion into a set of bins and characterize the expected peak violation of a safety constraint on a highly-cluttered sphere-based evaluation environment (Figure \ref{fig:dance1_results}, left). Broadly, we find that these expected trends do hold. The nominal policy, as expected, has no understanding of safety constraints, and thus experiences fairly consistent high rates of violation across the motion. Adding the penalty stage of our safety curriculum leads to a noticeable improvement in safety, but still, collisions are too frequent and at too significant of a depth for this to be considered safe. Only after the termination stage are collisions (nearly) eliminated -- some small violations of just a few mm can be observed in some of the most challenging segments of the motion (the one near \(t = 115 \ s\) corresponds to one of the motion's two cartwheels). 

In the rightmost plot of Figure \ref{fig:dance1_results}, we do observe that as we increase the policy's safety capabilities through each stage of our curriculum, this results in an increase in tracking error (measured via mean per-joint position error, MPJPE). In this evaluation, we specifically look at an \textit{unconstrained}, obstacle-free environment, to answer the question of ``does safety awareness impact the underlying motion tracking performance even when there are no nearby obstacles". While this is true, the effect is \textit{very minimal} -- compared to the nominal unsafe policy, the policy which has seen the full curriculum (termination) only sees increased MPJPE by a few percent. This is the cost of the adaptation procedure: the policy is no longer \textit{exactly} the nominal policy in an empty scene, but it is very close.

\subsection{Safe General Motion Tracking}
\label{sec:safe_gmt}

\begin{figure}
    \centering
    \smallskip
    \includegraphics[width=0.85\linewidth]{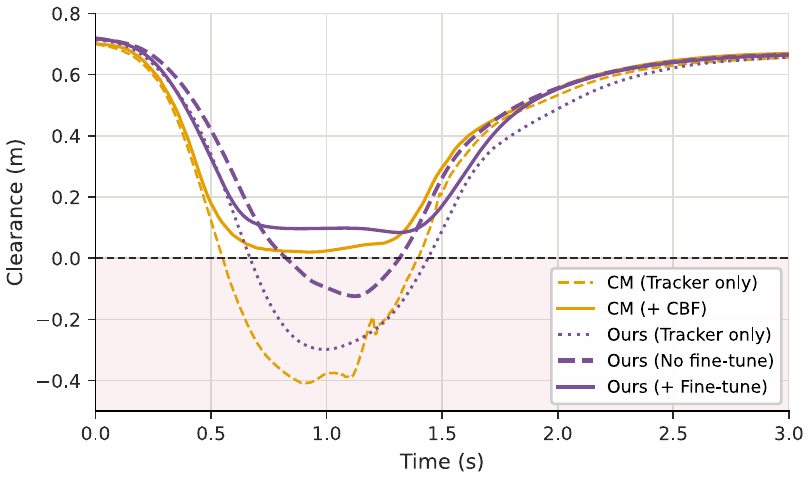}
    \caption{\textbf{How does a learned safety method compare to CBFs, when the model is well-known?} This paper's method is designed to work on the problem domains that are effectively \textit{impossible} to model for CBFs. But, if we operate on the domain where CBFs are valid, how does the performance compare? On the ``karate-chop" example from \cite{morton2026constrained} (denoted CM), we find that our safe general motion tracking policy is nominally OoD on this motion and constraint definition, but a fast (\(\approx 10\) minute, 1000 iteration) fine-tuning on this setting recovers constraint enforcement.}
    \label{fig:karate_comparison}
    \vspace{-3mm}
\end{figure}

Given the performance of this procedure on single motion tracking, a natural extension to this is general motion tracking. This is the setting targeted by \cite{morton2026constrained} -- though, in this work, the authors considered a purely model-based safety filter wrapping a general tracking policy (i.e. \cite{ze2025twist2} and \cite{luo2026sonic}). We then ask, how does this purely RL-based approach compare to a safety filter with an explicit model of the contact-constrained humanoid kinematics and dynamics?

Consider the ``karate-chop" motion from \cite{morton2026constrained}: a collision avoidance constraint is added between the hand of the robot and a planar obstacle, such that the hand (with the filter active) should not dip below a prescribed minimum height. Here, the authors show minimally-conservative behavior of the safety filter, with no additional training. 

How, then, does the method presented here compare? Using the same reference motion from the published data, we evaluate three methods against the data from \cite{morton2026constrained}: (1) a nominal general tracking policy trained with our pipeline (and no awareness of safety), (2) that same policy with the safety adaptation procedure applied exactly as in the single-reference-motion case, and (3) the safety-conditioned policy, but additionally fine-tuned on this specific motion and constraint definition. 

From Figure \ref{fig:karate_comparison}, we observe that compared to the nominal general motion tracker, the safety adaptation procedure reduces the collision penetration to around 35\% of its original value. This value is notably \textit{not} 0\% -- this motion and safety constraint is somewhat OoD given the training data and procedure. However, with a very short additional fine-tuning step on this setting (1000 iterations, around 10 minutes wall-clock time), we recover \textit{full collision avoidance} (though, with slightly more conservative behavior than that of \cite{morton2026constrained}). 

These findings imply the following: first, that when the model and state of the robot is well-known (this example is a double-support mode with no contact switching), a model-based safety filter can give the most minimally conservative behavior at the boundary of safety, without needing to re-train. However, when this assumption breaks down, our more general method can quickly adapt to new settings and constraint definitions. Interestingly, this suggests that a pipeline for safe humanoid deployment may be a procedure similar to this, where a general motion tracking policy is trained for arbitrary reference tracking, then safety is added in a general sense following the outline of Section \ref{sec:method}, followed by a final fine-tuning step to the expected distribution of motions and safety conditions seen in operation. As humanoids are often deployed with a very specific setting in mind, this procedure can help ensure that no motion or safety constraint at deployment time is OoD.

\subsection{Runtime-Tunable Safety Specification}

At deployment time, the designer is also likely interested in tuning the safe operation of the robot. Certain obstacles may require more conservative behavior than others (injury to a human is more critical to avoid than damage to the robot or environment), and thus, it would be beneficial to be able to adjust the behavior of the robot without fully retraining the policy, or repeating the safety stage with new parameters. 

\begin{figure}
    \smallskip
    \centering
    \includegraphics[width=.85\linewidth]{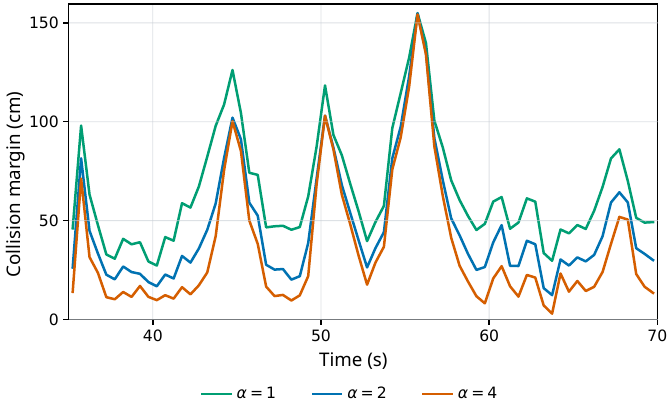}
    \caption{\textbf{Tunable conservatism at runtime}: As with CBFs, our representation's \(\alpha\) parameter serves as a tuning knob for how conservative the policy performs near the boundary of safety. Despite the policy only having been trained with \(\alpha=2\), we can reliably adjust this value to increase conservatism (low \(\alpha\)) or decrease it (high \(\alpha\)). Shown above: a segment of our \texttt{dance1} policy evaluated on the ``box" environment with this parameter varied.}
    \label{fig:alpha_comparison}
    \vspace{-3mm}
\end{figure}

Inspired by the runtime-configurable conservatism inherent to CBF safety filters, we experiment with tuning the equivalent conservatism parameter, \(\alpha\) (the exponential decay factor in the proximity metric of \eqref{eq:proximity}), in this setting. We consider two cases: one with \(\alpha\) doubled compared to what was seen during training, and another with it halved. As seen in Figure \ref{fig:alpha_comparison}, just as in CBFs, we find that these changes directly influence the conservatism of the policy with a consistently observed trend at every point. Lower values of \(\alpha\) imply more conservative behavior at the boundary of safety, \textit{and} this does not lead to new failure modes despite being slightly OoD compared to the values seen at training.

\textit{Remark}: An additional (trivial) runtime-tunable parameter is the collision margin -- effectively, how much each obstacle is ``inflated" above its nominal size before computing the observation terms to the policy. This is fully compatible with our representation as well, and effectively, this would simply shift up (in the \(y\) ``clearance" axis) all of the plots shown in this paper by the specified margin.

\subsection{Hardware validation}
\label{sec:hardware}

On hardware (Unitree G1), we successfully deployed our \textit{safety-conditioned} \texttt{dance1} policy for collision-free motion tracking, observing behavior in line with what we observed in simulation (Fig. \ref{fig:teaser}). For this experiment, our testing environment used elements similar to the ``box" and ``cylinder" evaluation environments of Fig. \ref{fig:eval_envs}: a small (3m \(\times\) 4m) rectangular workspace where the robot was allowed to operate, with a dynamically-repositioned cone obstacle added expressly to interfere with the motion. Perception was via motion capture, which tracked the pelvis of the robot, as well as the position of the obstacle (using onboard RGBD/lidar is left for future work). Despite the added complexity of hardware (model mismatch, sensor/measurement delays, communication and actuator lag, etc.), we find that the policy was able to maintain safety even when in the middle of tracking the highly unstable stumbling motions in the reference. Videos of the experiments, and comparisons to the behavior of the blind policy, can be found at our \href{https://amazon-far.github.io/safe_motion_tracking}{project webpage}.

\section{Conclusion}

In this work, we have presented a procedure for training \textit{safety-conditioned} motion tracking policies, seeking to find a balance between the competing objectives of safety and tracking, particularly in hard-to-model, highly dynamic motions. 
Still, there is much to be done before humanoid robots can be fully trusted (and ideally guaranteed) to operate safely amongst humans and highly constrained environments in the real world. In this work, we give up on strict guarantees of safety in exchange for fewer modeling assumptions, and certain motions (like \texttt{sprint1}) remain difficult to keep safe without %
significantly deviating from the reference. As mentioned in Sec. \ref{sec:hardware}, moving perception onboard is a key focus for follow-up work in this area. Looking forwards, the procedure suggested in Section \ref{sec:safe_gmt} -- a general tracker, a general safety adaptation, and a final fine-tuning to the motions and constraints of a specific deployment -- points towards a practical and safe future for humanoid control.

\balance
\bibliographystyle{IEEEtran}
\bibliography{references}

\end{document}